\documentclass[letterpaper,10pt,journal]{IEEEtran}
\usepackage[T1]{fontenc}
\usepackage{amsmath,amssymb}
\usepackage{graphicx}
\usepackage{booktabs,multirow,array}
\usepackage{cite,url}
\begin{document}
\title{Fuse--Assess--Refine: Recurrent Source-Referenced Self-Feedback for Infrared--Visible Image Fusion}
\author{Yuan~Ruan, Yiming~Sun, Jianyu~Miao, and Pengfei~Zhu}
\markboth{Preprint}{Ruan \MakeLowercase{\textit{et al.}}: Fuse--Assess--Refine}
\IEEEaftertitletext{\vspace{-\baselineskip}}
\maketitle
\begin{abstract}
Infrared and visible image fusion (IVIF) aims to combine visible appearance and
structure with infrared thermal information. Existing methods generally
prescribe fusion behavior through predefined objectives, task-specific
supervision, or external conditions. However, they generally lack a feedback
mechanism that jointly uses source-referenced pixel- and semantic-level
supervision to assess and refine the evolving fusion result. To address this,
we propose Fuse--Assess--Refine (FAR), a recurrent IVIF framework that
implements such feedback through an assess--refine--reassess loop without
requiring fused ground truth, task annotations, or external prompts. At each
step, the Source-Referenced Pixel Assessor derives evidence and correction
directions for visible structure, thermal saliency, and illumination by
comparing the current result with reliable source responses. The Semantic
Context Encoder learns annotation-free semantic context through DINOv2 distillation weighted by cross-modal agreement, and the Evidence-Gated Feature Refiner integrates these signals into multiscale feature updates. The updated result is reassessed to generate guidance for subsequent refinement, forming a recurrent feedback loop. Extensive comparative, downstream, and ablation experiments demonstrate the fusion performance of FAR and validate its source-referenced pixel- and semantic-level self-supervised feedback and recurrent refinement.
\end{abstract}


\section{Introduction}
\label{sec:introduction}

\IEEEPARstart{I}{nfrared} and visible image fusion (IVIF) aims to integrate the complementary
information captured by visible and infrared sensors into a single
image. Visible images capture scene appearance, textures, and structural
details, whereas infrared images reveal thermal distributions and salient
targets~\cite{liu2024infrared}. Combining these complementary cues benefits applications such as
autonomous driving, surveillance, and search and rescue~\cite{ma2019fusiongan, tang2022seafusion}.
Since a unique fused ground truth is generally unavailable, a desirable fusion
result should preserve reliable information from both source images while
presenting their complementary content in a coherent form. This calls for
preserving complementary source information at the pixel level while
maintaining semantic coherence at the scene level.

Recent learning-based IVIF methods mainly follow three paradigms:
representation-driven methods that learn multimodal reconstruction, decomposition, or generative
priors~\cite{li2018densefuse, ma2022swinfusion, zhao2023cddfuse, ma2019fusiongan, zhao2023ddfm};
task- or semantic-driven methods that incorporate downstream objectives or
high-level knowledge~\cite{liu2022tardal, tang2022seafusion}; and prompt-guided
methods that use text, regions, or masks to control the fusion
process~\cite{yi2024textif, wang2024terf, sun2026ctrlfuse}. Collectively, these
paradigms have advanced source preservation, task utility, and fusion
controllability by enriching the priors used to define what a desirable fused
image should contain. Yet these priors mainly describe desired properties of a
fused image.
Defining such properties alone does not reveal which complementary cues remain
insufficiently represented in a particular result, nor does it indicate how
fusion should adapt accordingly. Identifying and addressing these
result-specific insufficiencies without fused ground truth, task annotations,
or manually provided prompts therefore remains an open challenge.
\begin{figure}[!t]
  \centering
  \includegraphics[width=\linewidth]{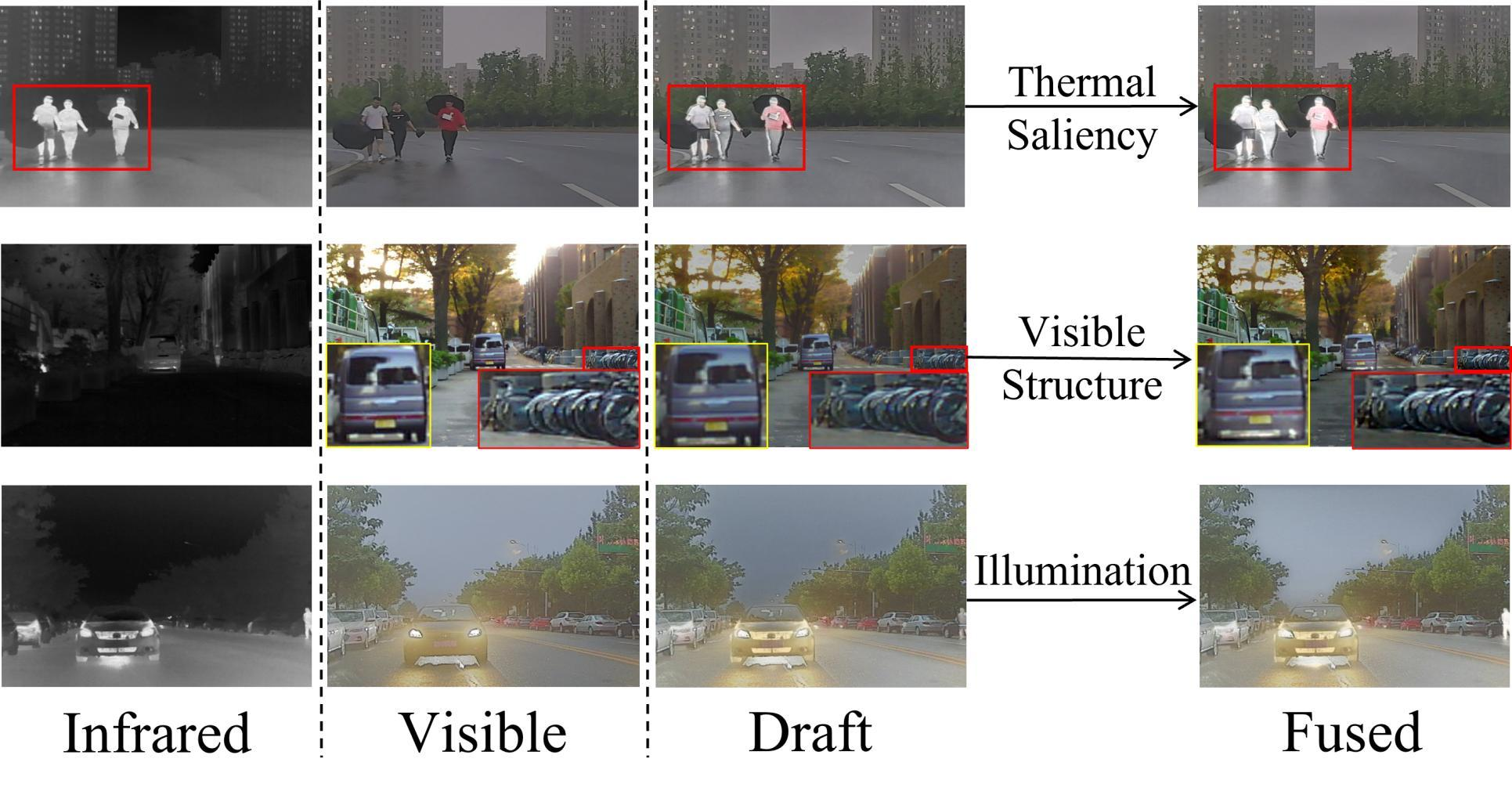}
  \caption{Qualitative refinement from drafts to FAR results.}
  \label{fig:motivation}
\end{figure}

Based on the above analysis, we note that the source pair itself provides a
natural basis for evaluating a fusion result. At the pixel level, the source
images provide direct references for examining whether their reliable
information is adequately retained in the current result. At the semantic level,
annotation-free pretrained representations capture cross-modal agreement and
scene organization, offering contextual information beyond local pixel
comparisons. These two levels are complementary: pixel comparisons expose
concrete source information that remains underrepresented, while semantic
context helps interpret and coordinate such information across the scene.
Because the relationship between the sources and the result can be reassessed
as fusion evolves, this evaluation can provide result-specific guidance for
subsequent refinement. This observation motivates source-referenced
self-feedback with complementary pixel- and semantic-level self-supervision, in
which the source images anchor the assessment process, while the current fusion
result participates in generating guidance for subsequent refinement.
Fig.~\ref{fig:motivation} illustrates how this
process adjusts an initial draft in thermal saliency, visible structure, and
illumination.

Building on this insight, we propose Fuse--Assess--Refine (FAR), a
recurrent IVIF framework that realizes source-referenced self-feedback through
three coordinated modules. FAR first extracts multiscale source features and
decodes an initial fusion draft. At each refinement step, the parameter-free
Source-Referenced Pixel Assessor (SPA) reassesses the current result against
reliable source responses and produces pixel-level evidence and correction
directions for visible structure, thermal saliency, and illumination. In
parallel, the Semantic Context Encoder (SCE) derives multiscale semantic
context from the current fusion features and aligned source features. It is
learned without semantic annotations through agreement-aware DINOv2
distillation~\cite{oquab2024dinov2}, with the teacher used only during
training. The Evidence-Gated Feature Refiner (EFR) then combines pixel
evidence, correction directions, aligned source features, and semantic context
to update the fusion features across scales. The updated result is decoded and
reassessed against the same source references, forming a recurrent loop whose
parameters are shared across refinement steps.

Our main contributions are summarized as follows:
\begin{itemize}
  \item We propose Fuse--Assess--Refine (FAR), a recurrent IVIF
  framework that closes an assess--refine--reassess loop by repeatedly
  evaluating the evolving fusion result against source references and feeding
  result-specific guidance into subsequent refinement.

  \item We introduce complementary source-referenced self-supervision at pixel
  and semantic levels: the parameter-free SPA derives step-specific evidence
  and source-consistent correction directions from unresolved source-response
  deficits, while SCE learns cross-scale semantic context from pair-specific,
  agreement-aware targets through training-only DINOv2 distillation.

  \item We design EFR to translate source-referenced feedback into gated
  feature corrections, with learned cue-specific weights distributing the
  updates across pyramid levels. Extensive comparative, downstream, and
  ablation experiments demonstrate the fusion performance of FAR and support
  its two-level self-supervision and recurrent feedback structure.
\end{itemize}

\section{Related Work}
  \textbf{Infrared and Visible Image Fusion.}
  Learning-based IVIF methods aim to preserve complementary source information
  through learned representations and fusion rules. DenseFuse performs dense
  feature aggregation within an auto-encoding framework, while CDDFuse and
  SwinFusion respectively explore feature decomposition and long-range
  cross-modal modeling~%
  \cite{li2018densefuse, zhao2023cddfuse, ma2022swinfusion}. FusionGAN and DDFM
  introduce adversarial and diffusion priors to improve perceptual
  quality~\cite{ma2019fusiongan, zhao2023ddfm}. Other methods address degradation and misalignment~\cite{li2025umcfuse,li2025mulfscap}. FusionINV and SDSFusion employ diffusion and semantic-task guidance, respectively~\cite{liang2025fusioninv,chen2025sdsfusion}. More recently, SeAFusion
  incorporates semantic task supervision, whereas CtrlFuse uses semantic prompts
  and masks for controllable fusion~%
  \cite{tang2022seafusion, sun2026ctrlfuse}. Task priors and language--mask guidance steer fusion~\cite{du2026tptaf,cao2025rwkvfusion}. Although these methods improve
  representation quality, task utility, or controllability, their fusion
  behavior is primarily governed by learned mappings, downstream objectives, or
  supplied conditions. FAR instead uses the source images as persistent
  references for assessing and refining the evolving fusion result.

  \textbf{Self-Supervised Fusion.}
  Self-supervised fusion methods address the absence of fused ground truth by
  deriving training constraints from the source images. U2Fusion, for example,
  learns adaptive source-preservation objectives without fused
  targets~\cite{xu2020u2fusion}. Learned measurements and transfer also guide fusion~\cite{liu2025denofusion,liu2024lpuif,wang2025stfuse}. Recent fusion methods use interactive feature embedding, cross reconstruction, pretrained masked autoencoders, and self-supervised segmentation consistency~\cite{zhao2024interactive,zhao2025freefusion,li2025maefuse,zhao2026ssvif}. Annotation-free representations from foundation
  models such as CLIP and DINOv2 further provide semantic knowledge for feature
  alignment or fusion guidance~%
  \cite{radford2021clip, oquab2024dinov2}. However, source-derived objectives are
  typically used as static training constraints, while semantic representations
  mainly serve as alignment targets or conditioning priors. FAR instead combines
  prediction-dependent pixel supervision with agreement-aware semantic
  distillation, allowing both levels of self-supervision to directly guide the
  fusion process.

  \textbf{Iterative Refinement.}
  Iterative methods improve image reconstruction through stage-wise or recurrent
  residual updates. MPRNet, for instance, progressively restores images using
  supervised multistage processing~\cite{zamir2021mprnet}. DSFuse trains with diffusion-based reconstruction feedback~\cite{yang2025dsfuse}. Such methods learn
  implicit corrections toward restoration targets, but do not explicitly
  measure how much reliable source information remains absent after each update.
  In contrast, FAR reassesses every updated fusion result against the same source
  references and uses the resulting pixel evidence together with semantic
  context to guide the next refinement step, forming a verifiable self-feedback
  process.
\begin{figure*}[!t]
    \centering
    \includegraphics[width=\linewidth]{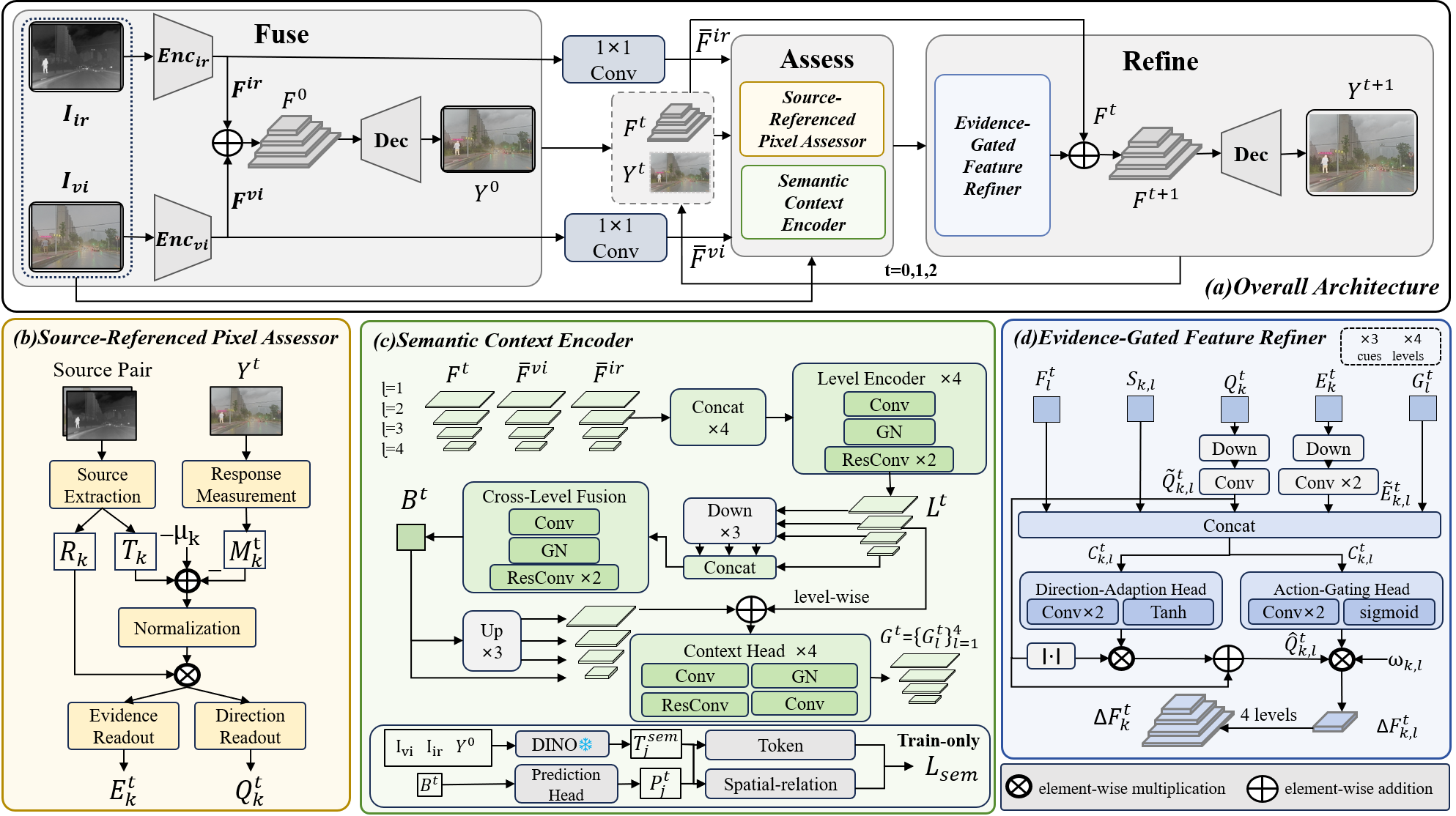} %
    \caption{Architecture of FAR. Panels (b), (c), and (d) show the Source-Referenced Pixel Assessor, Semantic Context Encoder, and Evidence-Gated Feature Refiner, respectively.}
    \label{fig:framework}
\end{figure*}

\section{Method}
\label{sec:method}

\subsection{Overall Architecture}
\label{sec:method_overall}

As illustrated in Fig.~\ref{fig:framework}(a), given a visible image
$\mathbf{I}^{vi}\in\mathbb{R}^{3\times H\times W}$ and an infrared image
$\mathbf{I}^{ir}\in\mathbb{R}^{1\times H\times W}$, FAR produces a fused
image $\mathbf{Y}\in\mathbb{R}^{1\times H\times W}$. Let
$\mathcal{L}=\{1,2,3,4\}$ index the pyramid levels. Two modality-specific
encoders with identical architectures extract feature pyramids
$\mathbf{F}^{vi}$ and $\mathbf{F}^{ir}$. At each level
$l\in\mathcal{L}$, the two branches initialize the fusion state symmetrically as
$\mathbf{F}_{l}^{0}=\mathbf{F}_{l}^{vi}+\mathbf{F}_{l}^{ir}$. A shared
decoder $\mathcal{D}$ reconstructs the initial draft
$\mathbf{Y}^{0}=\mathcal{D}(\mathbf{F}^{0})$ and is reused for all recurrent
predictions, where $\mathbf{F}^{t}=\{\mathbf{F}_{l}^{t}\}_{l\in\mathcal L}$
denotes the fusion pyramid at step $t$.

For recurrent feedback, each level of $\mathbf{F}^{vi}$ and
$\mathbf{F}^{ir}$ is independently transformed by a bias-free,
identity-initialized $1\times1$ convolution, producing the aligned source
features $\overline{\mathbf{F}}_{l}^{vi}$ and
$\overline{\mathbf{F}}_{l}^{ir}$. The aligned source pyramids are computed once and shared by SCE and EFR
throughout recurrence.

FAR recurrently refines the fusion pyramid $\mathbf{F}^{t}$ using
complementary pixel- and semantic-level self-supervised feedback. At each
step, the Source-Referenced Pixel Assessor (SPA) compares cue-specific source
responses with the current prediction and produces an evidence map
$\mathbf{E}_{k}^{t}$ and a correction direction $\mathbf{Q}_{k}^{t}$ for
each cue $k\in\mathcal{K}=\{v, t, i\}$, denoting visible structure, thermal
saliency, and illumination. In parallel, the Semantic Context Encoder (SCE)
derives multi-scale context $\mathcal{G}^{t}$ from the fusion and aligned
source pyramids. The Evidence-Gated Feature Refiner (EFR) combines these
signals to update the fusion state:
\begin{equation}
  \mathbf{F}^{t+1}
  =\mathbf{F}^{t}+\sum_{k\in\mathcal{K}}
    \operatorname{EFR}_{k}(\mathbf{F}^{t},\mathbf{S}_{k},
    \mathbf{E}_{k}^{t},\mathbf{Q}_{k}^{t};\mathcal{G}^{t}).
  \label{eq:far_feedback_loop}
\end{equation}
Here, $\mathbf{S}_{k}$ denotes the cue-associated aligned source pyramid.
For $t\in\{0,1,2\}$, the updated state is decoded as
$\mathbf{Y}^{t+1}=\mathcal{D}(\mathbf{F}^{t+1})$. Recurrent modules share
parameters across the three updates, and $\mathbf{Y}=\mathbf{Y}^{3}$ is the
final result.

\subsection{Encoder and Decoder}
\noindent\textbf{Encoder.}
FAR uses two encoders with the same architecture but independent parameters for
the visible and infrared inputs. The visible branch receives the three-channel
RGB image, whereas the infrared branch receives a single-channel image. With
the base width $C=32$, each branch produces a four-level feature pyramid:
\begin{equation}
\begin{split}
\mathbf{X}_{1}^{m} & \in \mathbb{R}^{C\times H\times W},\\
\mathbf{X}_{2}^{m}&\in\mathbb{R}^{2C\times H/2\times W/2},\\
\mathbf{X}_{3}^{m}&\in\mathbb{R}^{4C\times H/4\times W/4},\\
\mathbf{X}_{4}^{m}&\in\mathbb{R}^{8C\times H/8\times W/8},\\
\end{split}
\label{eq:supp_encoder_pyramid}
\end{equation}
where $m\in\{vi,ir\}$. The detailed configuration is summarized in
Table~\ref{tab:supp_encoder_configuration}.

\begin{table}[!t]
  \caption{Configuration of each modality-specific encoder branch.}
\label{tab:supp_encoder_configuration}
\centering
   \footnotesize
  \setlength{\tabcolsep}{2.5pt}
  \begin{tabular}{c c c c c}
    \toprule
    Level & Resolution & Channels & Blocks & Attention \\
    \midrule
    $L_1$ & $H\times W$       & $32$  & $2$ & CBAM \\
    $L_2$ & $H/2\times W/2$   & $64$  & $2$ & CBAM \\
    $L_3$ & $H/4\times W/4$   & $128$ & $4$ & CBAM \\
    $L_4$ & $H/8\times W/8$   & $256$ & $2$ & CBAM + global SA \\
    \bottomrule
  \end{tabular}
\end{table}

Each branch begins with a $3\times3$ convolution, group normalization, and
GELU at full resolution. An encoder stage contains a stack of residual
convolutional blocks followed by CBAM channel and spatial attention. Each
residual block first expands the channel width by a factor of two using a
$1\times1$ convolution, applies a $3\times3$ depthwise convolution, and
projects the features back with another $1\times1$ convolution. Group
normalization and GELU are used inside the block, and a residual connection
preserves its input. Between adjacent levels, a stride-two $3\times3$
convolution halves the spatial resolution and doubles the channel width.

At $L_4$, a four-head global self-attention block follows CBAM to provide
global context at the coarsest resolution. It uses pre-normalized
multi-head attention and a two-layer feed-forward network, both with residual
connections. The output projection of the attention layer and the final
feed-forward layer are zero-initialized, so the block starts from an identity
mapping.

Each modality branch has an independent feature pyramid network (FPN). At
every level, a $1\times1$ lateral projection is first applied. Starting from
$L_4$, the deeper feature is bilinearly upsampled, projected to the channel
width of the next finer level, and added to its lateral feature. A
$3\times3$ convolution followed by group normalization and GELU refines each
top-down fusion at $L_1$--$L_3$. The resulting visible and infrared pyramids
are encoded once for an image pair and reused throughout recurrence. 

\noindent\textbf{Decoder.}
FAR uses one normalization-free decoder for the initial draft and all
recurrent predictions. Given a four-level fusion pyramid, decoding starts from
$L_4$ and successively reconstructs $L_3$, $L_2$, and $L_1$. At each stage,
the deeper feature is bilinearly resized to the skip resolution and mapped by
a bias-free $3\times3$ convolution. The corresponding skip feature is mapped
by a bias-free $1\times1$ convolution, and the two projections are added:
\begin{equation}
\mathbf{D}_{l}
=\mathcal{B}_{l}\!\left(
\mathcal{P}_{l}^{up}\!\left(
\operatorname{Up}(\mathbf{D}_{l+1})\right)
+\mathcal{P}_{l}^{skip}(\mathbf{F}_{l})
\right),\qquad l\in\{1,2,3\},
\label{eq:supp_decoder_stage}
\end{equation}
where $\mathbf{D}_{4}=\mathbf{F}_{4}$, $\mathcal{P}_{l}^{up}$ denotes the bias-free $3\times3$ projection of the
upsampled deeper feature, $\mathcal{P}_{l}^{skip}$ denotes the bias-free
$1\times1$ projection of the skip feature at level $l$, and
$\mathcal{B}_{l}$ denotes two local residual blocks. Each residual block uses
two bias-free $3\times3$ convolutions with a GELU activation between them and
does not use normalization. The second convolution is zero-initialized,
providing an identity initialization for the residual path.

After the final stage reaches full resolution, a bias-free $3\times3$ local
filter and a $1\times1$ projection produce a one-channel image, followed by a
sigmoid that constrains the output to $[0,1]$. The upsampling and skip
projections are initialized as local identity mappings. The same decoder
parameters are applied to every fusion state:
\begin{equation}
\mathbf{Y}^{t}=\mathcal{D}(\mathcal{F}^{t}),
\qquad t\in\{0,1,2,3\}.
\label{eq:supp_shared_decoding}
\end{equation}

\subsection{Source-Referenced Pixel Assessor}
\label{sec:method_spa}

As shown in Fig.~\ref{fig:framework}(b), SPA is a parameter-free assessor with
cue-specific response extraction, reliability weighting, and directional
readout. Its parameter-free design ties feedback directly to measurable
source--result discrepancies. SPA separates assessment into evidence, which
characterizes the magnitude of reliable deficits, and direction, which
preserves cue-specific polarity and response scale for correction. It computes
fixed source references $\mathbf{T}_{k}$ and reliability maps
$\mathbf{R}_{k}$ once from the source pair, then measures the corresponding
response $\mathbf{M}_{k}^{t}$ from $\mathbf{Y}^{t}$ at each step. For cue $k$,
the unresolved deficit is
\begin{equation}
  \mathbf{D}_{k}^{t}
  =\mathcal{N}_{k}\!\left(
  [\mathbf{T}_{k}-\mathbf{M}_{k}^{t}-\mu_k]_{+}\right),
  \label{eq:spa_deficit}
\end{equation}
where $[x]_{+}=\max(x,0)$. The no-action margin $\mu_k$ suppresses negligible
deficits, and $\mathcal{N}_{k}$ performs cue-specific relative normalization.
SPA computes the evidence as
$\mathbf{E}_{k}^{t}=\mathcal{A}_{k}(\mathbf{R}_{k}\odot
\mathbf{D}_{k}^{t})$ and the direction as
$\mathbf{Q}_{k}^{t}=\Pi_k(\mathbf{R}_{k}\odot\mathbf{D}_{k}^{t})$.
$\mathcal{A}_k$ aggregates the reliable deficit, whereas $\Pi_k$ restores its
source polarity and response scale; $\odot$ denotes element-wise
multiplication.

For each cue $k$, $\mathbf{T}_{k}$ and $\mathbf{S}_{k}$ are derived from the
same source modality but serve different roles. SPA compares
$\mathbf{T}_{k}$ with $\mathbf{M}_{k}^{t}$ to compute the response deficit,
whereas EFR uses $\mathbf{S}_{k}$ as the cue-associated source feature when
constructing the feature correction. For illumination, the same globally
selected modality determines both $\mathbf{T}_{i}$ and $\mathbf{S}_{i}$.

$\mathbf{T}_{v}$ is the multiscale local-contrast magnitude of reliable visible
structures, and $\mathbf{T}_{t}$ is the infrared intensity response over
reliable thermal regions. For illumination, SPA selects one source globally:
infrared is used only when it has sufficient intensity range and a higher mean
intensity than visible luminance; otherwise, visible is used.
$\mathbf{T}_{i}$ is the low-frequency brightness field of the selected source.

\subsection{Semantic Context Encoder}
\label{sec:method_sce}

As shown in Fig.~\ref{fig:framework}(c), SCE complements local pixel evidence
with shared cross-scale context derived from the fusion and aligned source
pyramids. This lightweight convolutional student comprises four level encoders,
a cross-level fusion block, and four context heads. At level $l$, it forms the
local representation
\begin{equation}
  \mathbf{L}_{l}^{t}
  =\operatorname{LE}_{l}\!\left(
    \operatorname{Concat}\!\left(
      \mathbf{F}_{l}^{t},\overline{\mathbf{F}}_{l}^{vi},
      \overline{\mathbf{F}}_{l}^{ir}\right)\right).
  \label{eq:sce_local}
\end{equation}
We downsample these local representations to the coarsest resolution,
concatenate them, and use the cross-level fusion block to obtain a shared
cross-scale bottleneck:
\begin{equation}
  \mathbf{B}^{t}
  =\operatorname{CLF}\!\left(
    \operatorname{Concat}\!\left(
      \left\{\operatorname{Down}_{l}(\mathbf{L}_{l}^{t})\right\}_{l\in\mathcal{L}}\right)\right).
  \label{eq:sce_global}
\end{equation}
At each level, the context head combines the local representation with the
upsampled bottleneck to produce semantic guidance for EFR:
\begin{equation}
  \mathbf{G}_{l}^{t}
  =\operatorname{CH}_{l}\!\left(
    \mathbf{L}_{l}^{t}+\operatorname{Up}_{l}(\mathbf{B}^{t})\right).
  \label{eq:sce_context}
\end{equation}
The resulting context pyramid
$\mathcal{G}^{t}=\{\mathbf{G}_{l}^{t}\}_{l\in\mathcal{L}}$ is shared by all
cue-specific EFR branches.

Each level encoder uses a $1\times1$ projection, group normalization, GELU,
and two residual blocks. The cross-level block mixes the resized local
representations with a $1\times1$ projection and two residual blocks, while
each context head uses a $3\times3$ projection, a residual block, and a final
$1\times1$ projection.

To induce semantic organization in $\mathcal{G}^{t}$, we train SCE without
semantic annotations using a frozen DINOv2 teacher. Let
$j\in\{1,\ldots,4\}$ index its last four blocks, and let
$\widetilde{\mathbf{Z}}_{j}^{vi}$,
$\widetilde{\mathbf{Z}}_{j}^{ir}$, and $\widetilde{\mathbf{Z}}_{j}^{0}$ be
channel-wise normalized teacher features of the two sources and initial draft.
Here, $\mathcal N$ denotes channel-wise $\ell_2$ normalization. Their
position-wise channel agreement is
$\mathbf{A}_{j}=(1+\langle\widetilde{\mathbf{Z}}_{j}^{vi},
\widetilde{\mathbf{Z}}_{j}^{ir}\rangle)/2$.
The agreement-aware target blends source consensus with the initial draft.
Source consensus is emphasized where the two source representations agree,
whereas the initial fusion draft provides an integrated fallback where they
differ:
\begin{equation}
  \mathbf{T}_{j}^{sem}
  =\mathcal{N}\!\left(
    \mathbf{A}_{j}\odot\mathcal{N}\!\left(
    \widetilde{\mathbf{Z}}_{j}^{vi}+\widetilde{\mathbf{Z}}_{j}^{ir}\right)
    +(1-\mathbf{A}_{j})\odot\widetilde{\mathbf{Z}}_{j}^{0}\right).
  \label{eq:sce_semantic_target}
\end{equation}
$\mathbf{T}_{j}^{sem}$ is fixed across recurrent steps. Four heads attached to
$\mathbf{B}^{t}$ predict the corresponding teacher features
$\mathbf{P}_{j}^{t}$. Token-level alignment transfers position-wise semantics,
while the spatial-relation loss preserves scene organization across locations.
The teacher and prediction heads are removed at inference.

\subsection{Evidence-Gated Feature Refiner}
\label{sec:method_efr}

As shown in Fig.~\ref{fig:framework}(d), EFR maps image-domain evidence and
directions to scale-aware feature corrections. Since the three cues require
different correction behaviors, EFR employs structurally identical but
parameter-separate branches whose weights are shared across recurrent steps.
Each branch contains a direction projector, an evidence encoder, a
direction-adaptation head, and an action-gating head. The cue-specific source
pyramids are $\mathbf{S}_{v}=\overline{\mathbf{F}}^{vi}$ and
$\mathbf{S}_{t}=\overline{\mathbf{F}}^{ir}$. For illumination,
$\mathbf{S}_{i}$ is selected once for the entire image pair from
$\{\overline{\mathbf{F}}^{vi},\overline{\mathbf{F}}^{ir}\}$ using the same
global source selection as SPA. At level $l$, $\mathbf{Q}_{k}^{t}$ is downsampled to the
resolution of $\mathbf{F}_{l}^{t}$ (unchanged for $l=1$) and mapped by a
bias-free $3\times3$ convolution to obtain
$\widetilde{\mathbf{Q}}_{k, l}^{t}$. Likewise, $\mathbf{E}_{k}^{t}$ is
downsampled and embedded by two $3\times3$ convolutional layers to
obtain $\widetilde{\mathbf{E}}_{k, l}^{t}$. Let $\mathbf{S}_{k, l}$ denote the
level-$l$ feature of $\mathbf{S}_{k}$. EFR then constructs the joint condition
\begin{equation}
  \mathbf{C}_{k, l}^{t}
  =\operatorname{Concat}\!\left(
    \mathbf{F}_{l}^{t},\mathbf{S}_{k, l},
    \widetilde{\mathbf{Q}}_{k, l}^{t},
    \widetilde{\mathbf{E}}_{k, l}^{t},
    \mathbf{G}_{l}^{t}\right).
  \label{eq:efr_condition}
\end{equation}
The direction-adaptation head produces the adapted direction
$\widehat{\mathbf{Q}}_{k, l}^{t}$:
\begin{equation}
  \widehat{\mathbf{Q}}_{k, l}^{t}
  =\widetilde{\mathbf{Q}}_{k, l}^{t}
    +\tanh\!\left(\operatorname{DAH}_{k, l}(\mathbf{C}_{k, l}^{t})\right)
    \odot|\widetilde{\mathbf{Q}}_{k, l}^{t}|.
  \label{eq:efr_direction}
\end{equation}
where $|\cdot|$ denotes the element-wise absolute value.
The action-gating head produces a spatial gate that controls where and how
strongly the adapted direction contributes to the feature correction:
\begin{equation}
  \Delta\mathbf{F}_{k, l}^{t}
  =\omega_{k, l}\,\sigma\!\left(\operatorname{AGH}_{k, l}(\mathbf{C}_{k, l}^{t})\right)
    \odot\widehat{\mathbf{Q}}_{k, l}^{t}.
  \label{eq:efr_correction}
\end{equation}
Both heads are lightweight and two-layer: the former uses two $3\times3$
convolutions, and the latter a $3\times3$ followed by a $1\times1$
convolution. Here, $\sigma$ is the sigmoid function, and $\omega_{k, l}$ is a
learned weight that allocates each cue-specific correction across pyramid
levels and is normalized over the four levels by a within-cue softmax. The
hyperbolic tangent bounds the direction adjustment while preserving its
polarity. The residuals form the cue-specific update pyramid
$\Delta\mathbf{F}_{k}^{t}
=\{\Delta\mathbf{F}_{k, l}^{t}\}_{l\in\mathcal{L}}$.

\subsection{Training Objectives}
\label{sec:method_objective}

For recurrent refinement, the training objective is
\begin{equation}
  \mathcal{L}
  =\lambda_r\sum_{t=1}^{T}\alpha_t
    \mathcal{L}_{\mathrm{fusion}}(\mathbf{Y}^{t})
    +\lambda_{sem}\mathcal{L}_{\mathrm{sem}}
    +\mathcal{L}_{\mathrm{feedback}}.
  \label{eq:far_objective}
\end{equation}
The feedback term is
\begin{equation}
  \mathcal{L}_{\mathrm{feedback}}
  =\lambda_{cl}\mathcal{L}_{\mathrm{closure}}
    +\lambda_{pr}\mathcal{L}_{\mathrm{preserve}}.
  \label{eq:far_feedback_objective}
\end{equation}
These terms supervise source-consistent fusion, semantic organization,
deficit closure, and preservation in low-evidence regions, respectively.
We use $T=3$ recurrent steps and
$(\alpha_1,\alpha_2,\alpha_3)=(1/4,1/4,1/2)$, assigning more fusion
supervision to the final prediction. In Stage 2, the coefficients are
$\lambda_r=0.5$, $\lambda_{sem}=0.1$, $\lambda_{cl}=1.0$, and
$\lambda_{pr}=0.1$. In Stage 1, the objective is
$0.5\mathcal{L}_{\mathrm{fusion}}(\mathbf{Y}^{0})$.

The fusion loss combines gradient, intensity, and perceptual terms. The first two use the pixelwise maximum of the source gradients and intensities as targets. The perceptual term sums the squared distances between pretrained VGG features of the output and each source, normalized by the number of features at each layer.

For the semantic loss, each teacher block and refinement step contributes a cosine-distance term weighted at each position by $(1+A_{j,p})/2$. We add a spatial-relation term with weight 0.1. It applies a smooth $\ell_1$ loss to the difference between student and target token-similarity matrices after adaptive pooling to $18\times18$ and channel normalization.

For feedback supervision, let $e_{k,b}^{t}$ denote the mean SPA evidence for cue $k$ over its source-supported pixels in sample $b$ at step $t$. Samples with empty support are omitted for that cue. With the starting evidence detached for each transition, define
\begin{equation}
  r_{k,b}^{t} =
  \frac{e_{k,b}^{t+1}-e_{k,b}^{t}}
       {\max(e_{k,b}^{t},10^{-4})}.
\end{equation}
The closure loss averages $2[r_{k,b}^{t}]_+-[-r_{k,b}^{t}]_+$ over valid samples, cues, and steps with equal cue weights. Increases in evidence therefore receive twice the weight of equally sized decreases. For preservation, let $E_{\max}^{0}$ be the pixelwise maximum of the three initial evidence maps. The low-evidence weight $W_{\rm low}$ is one minus the clipped result of applying $7\times7$ max pooling and then $7\times7$ average pooling to $E_{\max}^{0}$. The preservation loss is
\begin{equation}
  \mathcal L_{\mathrm{preserve}} =
  \frac{\sum_p W_{\rm low,p}|Y^T_p-Y^0_p|}
       {\max(\sum_p W_{\rm low,p},1)} .
\end{equation}

\noindent\textbf{Training-Only Semantic Distillation.}
During Stage 2, a frozen DINOv2 teacher extracts features from the visible image, infrared image, and initial draft. Its last four blocks provide agreement-aware semantic targets that combine source consensus with the initial-draft fallback. These targets are computed once for each image pair and remain fixed across recurrent steps.

At step $t$, the SCE bottleneck $\mathbf{B}^{t}$ is fed to four independent prediction heads, one for each teacher block. Each head uses a $3\times3$ projection, group normalization, GELU, a residual block, and a final $1\times1$ projection. The resulting predictions are resized to the teacher resolution and trained with the token- and spatial-relation objectives described above. The DINOv2 teacher remains frozen, and the prediction heads are removed at inference.

\section{Experiments}
\subsection{Experimental Setting}

\noindent \textbf{Implementation Details.} We conduct experiments on two RTX 4090 GPUs, using the AdamW optimizer with a learning rate of $1\times10^{-4}$ and a batch size of 4 for 100 epochs. Training has two stages. We first train the fusion network for 40 epochs, then freeze it and train the alignment layers, SCE, and EFR for 60 epochs. SPA is parameter-free, and DINOv2 remains frozen. Table~\ref{tab:supp_stage_trainability} lists the parameters trained in each stage.
  \begin{table}[!t]
    \caption{Stage-wise trainability and parameter counts of FAR components.
    The SCE count includes 1,263,616 training-only prediction-head parameters;
    excluding them, SCE has 1,842,688 parameters at inference.}
\label{tab:supp_stage_trainability}
\centering
    \footnotesize
    \setlength{\tabcolsep}{2.5pt}
    \begin{tabular}{l r c c}
      \toprule
      Module & \# Params & Stage 1 & Stage 2 \\
      \midrule
      Modality-specific encoders & 4,287,808  & Trainable & Frozen \\
      Shared decoder             & 1,191,969  & Trainable & Frozen \\
      Alignment layers           & 174,080    & Frozen & Trainable \\
      SPA                        & 0          & \multicolumn{2}{c}{Parameter-free} \\
      SCE                        & 3,106,304  & Frozen & Trainable \\
      EFR                        & 19,067,340 & Frozen & Trainable \\
      DINOv2 teacher             & 86,583,552 & Frozen & Frozen \\
      \bottomrule
    \end{tabular}
    
  \end{table}

\noindent \textbf{Datasets.}
We conducted experiments on three publicly available datasets, i.e., FMB~\cite{liu2023multi}, MSRS~\cite{Tang2022PIAFusion}, and DroneVehicle~\cite{Sun2022DroneBasedRC}.

We used random training, validation, and test splits. FMB contains 1,500 onboard image pairs (1,200/150/150), and MSRS contains 1,444 onboard pairs (1,156/144/144). For DroneVehicle, we repartitioned the official test set of 8,980 images into 7,184 training, 898 validation, and 898 test images.

\noindent \textbf{Competing Methods.}
We compared 7 state-of-the-art methods on 3 publicly available datasets. In these comparison methods, LDFusion~\cite{wang2024infrared} is the CLIP-based language-driven image fusion method, MetaFusion~\cite{zhao2023metafusion} is the object-detection-guided method, and SeAFusion~\cite{tang2022seafusion} and SAGE~\cite{wu2025every} are the semantic-prior-driven methods. EMMA~\cite{zhao2024equivariant} is the equivariant self-supervised method, CoCoNet~\cite{liu2024coconet} is the coupled contrastive-learning-based method, and SigFusion~\cite{wang2026sigfusion} is the signal-level self-supervised image fusion method.

\begin{table*}[!t]
\caption{Quantitative comparison of fusion performance on FMB, MSRS, and DroneVehicle. Bold and underlining indicate the best and second-best results, respectively.}
\label{tab:fusion_comparison}
\centering
\footnotesize
\setlength{\tabcolsep}{2pt}
\begin{tabular}{@{}lccccc@{\hspace{5pt}}ccccc@{\hspace{5pt}}ccccc@{}}
\toprule
\multirow{2}{*}{Method} 
& \multicolumn{5}{c}{FMB}
& \multicolumn{5}{c}{MSRS}
& \multicolumn{5}{c}{DroneVehicle} \\
\cmidrule(lr){2-6}
\cmidrule(lr){7-11}
\cmidrule(l){12-16}
& $Q_{cb}$$\uparrow$ & VIF$\uparrow$ & $Q_{abf}$$\uparrow$ & $N_{abf}$$\downarrow$ & SSIM$\uparrow$
& $Q_{cb}$$\uparrow$ & VIF$\uparrow$ & $Q_{abf}$$\uparrow$ & $N_{abf}$$\downarrow$ & SSIM$\uparrow$
& $Q_{cb}$$\uparrow$ & VIF$\uparrow$ & $Q_{abf}$$\uparrow$ & $N_{abf}$$\downarrow$ & SSIM$\uparrow$ \\
\midrule

SeAFusion   &0.458&0.902&\underline{0.654}&0.023&0.739&\textbf{0.575}&\underline{1.030}&\underline{0.676}&0.015&\underline{0.708}&0.471&0.646&0.512&0.039&0.645\\
MetaFusion     &0.441&0.864&0.454&0.200&0.661&0.487&0.736&0.471&0.097&0.641&\underline{0.514}&0.588&0.299&0.221&0.471\\
COCO       &0.389&0.795&0.389&0.227&0.596&0.475&0.717&0.281&0.236&0.378&0.479&0.569&0.358&0.146&0.548\\
LDFusion   &0.426&0.784&0.510&0.112&0.668&0.475&0.817&0.438&0.116&0.535&0.443&0.501&0.392&0.053&0.597\\
EMMA     &\underline{0.461}&0.937&0.648&0.0341&0.736&0.562&1.026&0.643&0.024&\textbf{0.710}&0.492&0.620&0.480&0.042&\underline{0.653}\\
SAGE &0.448&0.873&0.637&0.0252&\textbf{0.752}&0.495&0.763&0.540&\textbf{0.010}&0.688&0.441&0.543&0.406&\textbf{0.027}&0.625\\
SigFusion      &0.459&\underline{0.953}&\textbf{0.676}&\underline{0.022}&0.741&0.536&0.903&0.614&0.015&0.700&0.481&\underline{0.722}&\underline{0.531}&\underline{0.038}&\textbf{0.661}\\
FAR (ours)         &\textbf{0.472}&\textbf{1.033}&\textbf{0.676}&\textbf{0.016}&\underline{0.748}&\underline{0.565}&\textbf{1.069}&\textbf{0.684}&\underline{0.013}&0.695&\textbf{0.531}&\textbf{0.824}&\textbf{0.644}&\textbf{0.027}&\underline{0.653}\\
\bottomrule
\end{tabular}

\end{table*}

\noindent \textbf{Evaluation Metrics.}
We evaluate performance using five metrics: $\mathrm{Q_{cb}}$, $\mathrm{VIF}$, $\mathrm{Q_{ab/f}}$, $\mathrm{N_{ab/f}}$, and $\mathrm{SSIM}$, which measure perceptual fusion quality, information fidelity, edge preservation, artifacts, and structural similarity, respectively. Except for $\mathrm{N_{ab/F}}$ (lower is better), higher scores are preferred.

\begin{figure}[!t]
    \centering
    \includegraphics[width=\linewidth]{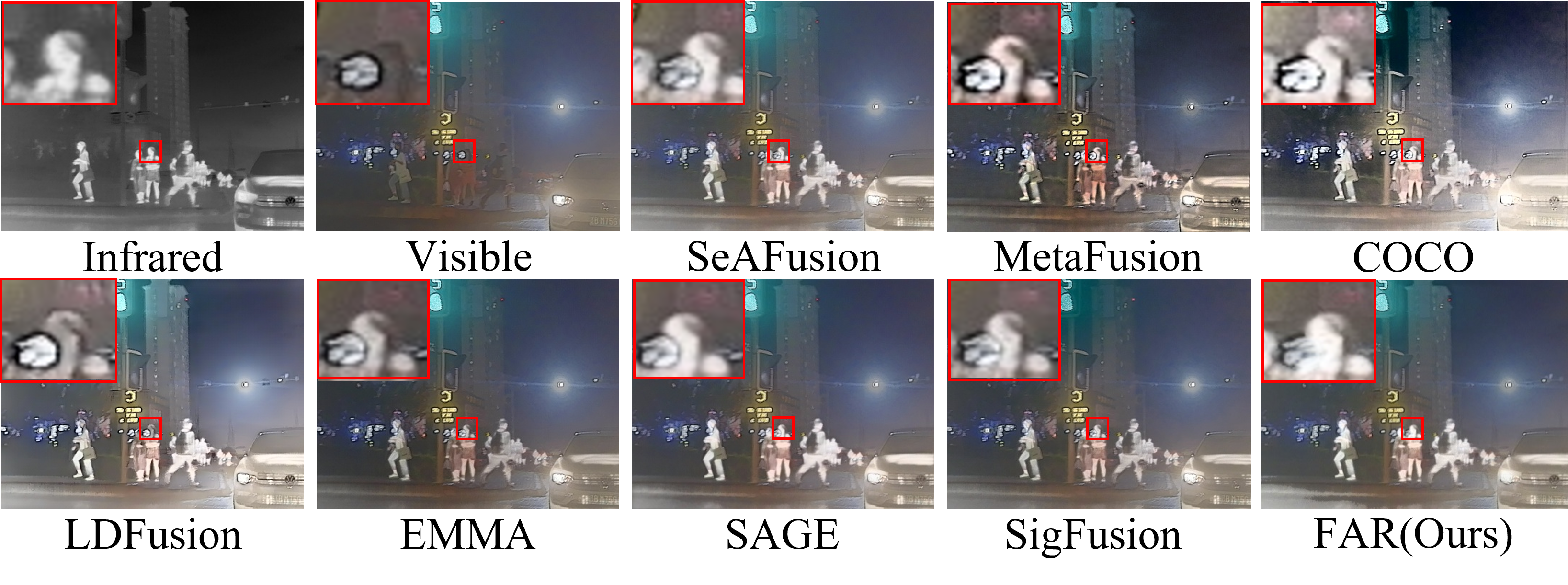} %
    \caption{Qualitative comparisons of various methods on representative images from the FMB dataset.}
    \label{fig:FMB_quality}
\end{figure}

\begin{figure}[!t]
    \centering
    \includegraphics[width=\linewidth]{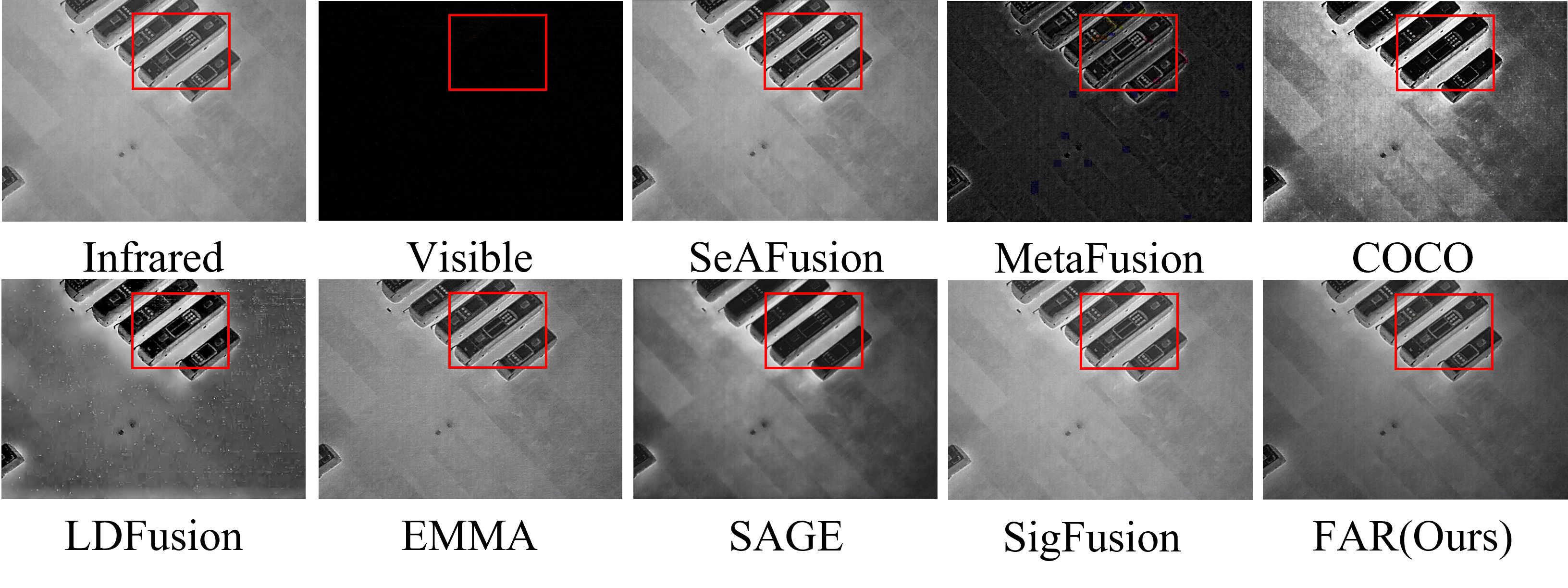} %
    \caption{Qualitative comparisons of various methods on representative images from the DroneVehicle dataset.}
    \label{fig:drone_quality}
\end{figure}

\subsection{Evaluation on the FMB Dataset}
\noindent \textbf{Quantitative Comparisons.}
The quantitative results on the FMB dataset are summarized in Table~\ref{tab:fusion_comparison}. FAR ranks first in $Q_{CB}$, VIF, $Q_{AB/F}$, and $N_{AB/F}$, and second in SSIM. The results indicate that FAR preserves complementary visual information and source structures while introducing fewer fusion artifacts. This balanced performance arises from its source-referenced assessment, which detects overlooked pixel-level and semantic evidence and progressively restores it during recurrent refinement.

\noindent \textbf{Qualitative Comparisons.}
Fig.~\ref{fig:FMB_quality} presents a qualitative comparison, with the foreground pedestrian highlighted and enlarged by the red boxes. Under strong illumination interference, the competing methods are affected to varying degrees by visible-light overexposure, which contaminates the pedestrian region and disrupts its original thermal structure. In contrast, our method better suppresses the influence of intense light while preserving a more complete and distinguishable pedestrian thermal response. Overall, our method achieves a better balance between maintaining thermal target integrity and preserving the natural appearance of the surrounding scene.

\subsection{Evaluation on the DroneVehicle Dataset}
\noindent \textbf{Quantitative Comparisons.}
As shown in Table~\ref{tab:fusion_comparison}, FAR maintains its superiority on DroneVehicle, obtaining the best results in four of the five metrics and a competitive SSIM. More importantly, its advantages in information fidelity, boundary preservation, and artifact suppression remain evident in complex vehicle scenes. The consistent performance across datasets confirms that recurrent optimization using the source pair provides reliable guidance across different scenarios, allowing FAR to generalize without fused ground truth or external prompts and produce results favorable for downstream perception tasks.

\noindent \textbf{Qualitative Comparisons.}
Fig.~\ref{fig:drone_quality} shows the fusion results for the nighttime low-illumination scene from the DroneVehicle dataset. The visible image suffers from severe information loss. COCO and LDFusion introduce noticeable dot-pattern noise, grid-like artifacts, and ground texture contamination when incorporating infrared information. MetaFusion is too dark, and the roof textures are missing in COCO, LDFusion, and SAGE. In contrast, our method produces a cleaner fusion image with more complete structural integrity. 

\subsection{Evaluation on the MSRS Dataset}
\begin{figure*}[!t]
\centering
\includegraphics[width=\linewidth]{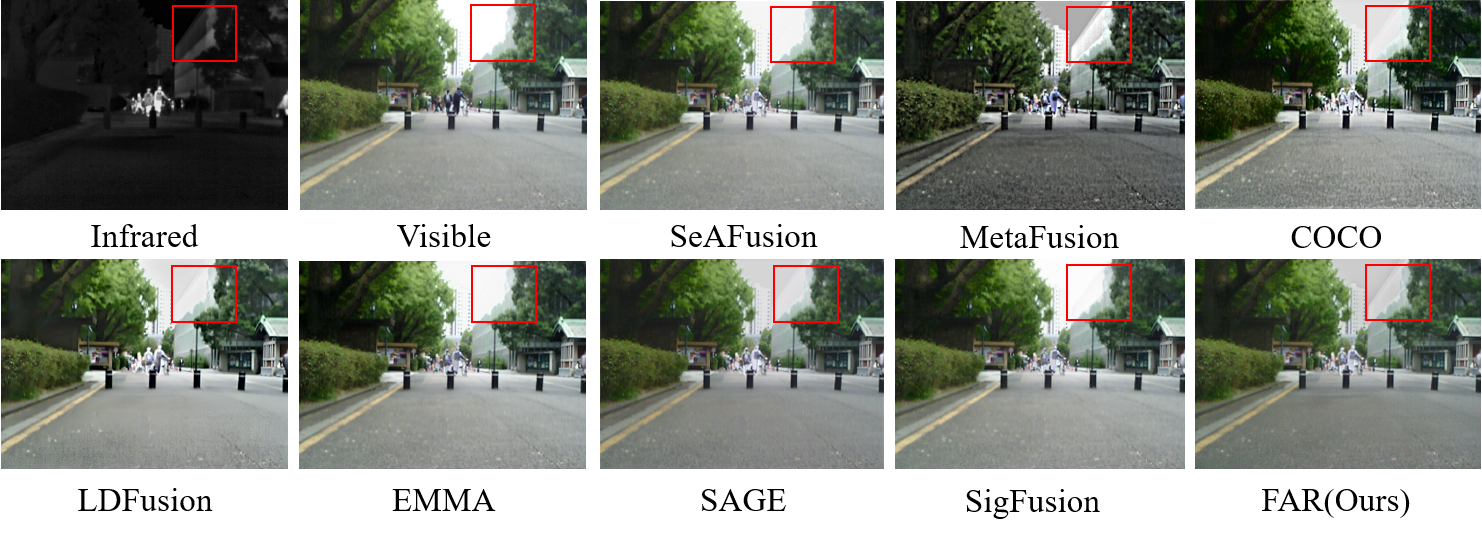}
\caption{Qualitative comparison of fusion methods on MSRS. The enlarged patches show the boundary between the building and the tree canopy.}
\label{fig:msrs}
\end{figure*}

On MSRS, FAR achieves the best VIF and $Q_{\mathrm{abf}}$ scores, reaching 1.069 and 0.684, respectively, while ranking second in $Q_{\mathrm{cb}}$ with 0.565 and in $N_{\mathrm{abf}}$ with 0.013. Its SSIM score is 0.695, which remains competitive but is lower than those of EMMA, SeAFusion, and SigFusion. The leading VIF indicates that FAR preserves more information from the source modalities, and the best $Q_{\mathrm{abf}}$ reflects more effective transfer of source edges and gradients. Meanwhile, the second-best $Q_{\mathrm{cb}}$ suggests strong preservation of perceptually relevant contrast, and the low $N_{\mathrm{abf}}$ indicates that the improved edge transfer is not accompanied by substantial artificial information or fusion artifacts. Although FAR does not lead in SSIM, its combined performance on VIF, $Q_{\mathrm{abf}}$, $Q_{\mathrm{cb}}$, and $N_{\mathrm{abf}}$ shows that its main advantage on MSRS lies in preserving complementary visual information and structural details while controlling fusion-induced artifacts. Fig.~\ref{fig:msrs} illustrates a low-contrast daytime scene. The distant facade produces a strong infrared response. FAR retains its diagonal boundary against the tree canopy and preserves the brightness transition at the building edge.

\begin{table*}[!t]
\caption{Semantic segmentation performance on FMB (IoU and mIoU, \%). Bold indicates the best result.}
\label{tab:fmb_seg}
\centering
\footnotesize
\setlength{\tabcolsep}{2pt}
\begin{tabular}{@{}lcccccccccccccccc@{}}
\toprule
Method &
Bg &
Road &
Side. &
Bldg. &
Lamp &
Sign &
Veg. &
Sky &
Pers. &
Car &
Truck &
Bus &
Motor. &
Bike &
Pole &
mIoU \\
\midrule

Infrared &
26.398 & 86.223 & 29.350 & 84.835 & 39.086 & 74.785 &
85.865 & 93.826 & 69.126 & 84.610 & 14.873 & 51.124 &
72.162 & 0.000 & 45.117 & 57.159 \\

Visible &
30.814 & 84.762 & 30.133 & 84.734 & 41.377 & 89.632 &
87.793 & 93.821 & 60.023 & 84.410 & 78.212 & 80.177 &
83.027 & 0.000 & 55.938 & 65.657 \\

SeAFusion &
30.752 & 86.748 & 32.271 & 86.552 & 43.958 & 91.321 &
88.421 & 94.300 & 70.644 & 87.095 & 70.874 & 89.886 &
\textbf{85.370} & 38.987 & 56.896 & 70.272 \\

MetaFusion &
31.042 & 85.608 & 32.134 & 86.361 & 50.173 & 90.728 &
88.577 & 94.515 & 69.828 & 86.668 & 75.386 & 84.427 &
83.871 & 25.926 & 58.465 & 69.581 \\

COCO &
32.657 & 86.071 & 33.232 & 86.365 & \textbf{52.183} & 90.941 &
88.594 & 94.337 & 70.598 & 86.690 & 74.687 & 84.254 &
83.883 & 0.000 & 59.119 & 68.241 \\

LDFusion &
32.506 & 85.930 & 31.306 & 86.296 & 45.521 & 91.230 &
88.811 & 94.648 & 69.269 & 86.785 & 70.576 & 87.663 &
75.675 & \textbf{66.148} & 57.704 & 71.338 \\

EMMA &
32.562 & \textbf{87.150} & 32.800 & 86.336 & 49.484 & 91.304 &
88.055 & 93.966 & 70.910 & 87.014 & 77.579 & 91.821 &
82.302 & 0.000 & 57.933 & 68.614 \\

SAGE &
\textbf{34.316} & 86.732 & \textbf{35.596} & 86.834 & 49.361 & \textbf{91.466} &
88.148 & 94.510 & 69.437 & 87.259 & 85.751 & 87.196 &
83.250 & 0.000 & 57.412 & 69.151 \\

SigFusion &
30.168 & 86.347 & 31.081 & 86.364 & 45.463 & 87.996 &
87.676 & 93.684 & 69.378 & 86.674 & \textbf{86.798} & 91.664 &
83.337 & 0.000 & 56.657 & 68.219 \\

FAR &
31.191 & 87.038 & 34.678 & \textbf{87.527} & 46.554 & 90.291 &
\textbf{89.145} & \textbf{94.858} & \textbf{71.747} & \textbf{87.895} & 78.326 & \textbf{92.087} &
81.395 & 54.666 & \textbf{59.593} & \textbf{72.466} \\
\bottomrule
\end{tabular}

\end{table*}

\begin{table}[!t]
\caption{Object detection performance on DroneVehicle (AP$_{50:95}$ and mAP$_{50:95}$, \%). Bold and underlining indicate the best and second-best results, respectively.}
\label{tab:dv_ap5095}
\centering
\footnotesize
\setlength{\tabcolsep}{2.5pt}
\renewcommand{\arraystretch}{1.05}

\begin{tabular}{@{}lcccccc@{}}
\toprule
Method & Car & Truck & Bus & Van & Freight & mAP$_{50:95}$ \\
\midrule
Infrared    & 62.33 & 53.73 & 60.27 & 42.84 & 41.34 & 52.10 \\
Visible    & 40.53 & 32.28 & 50.30 & 33.33 & 20.23 & 35.33 \\
SeAFusion   & \underline{66.59} & 53.93 & 74.28 & 43.10 & \underline{47.03} & 56.99 \\
MetaFusion  & 66.26 & \textbf{56.18} & 72.42 & 42.25 & 45.19 & 56.46 \\
COCO  & 65.53 & 52.96 & 72.27 & 39.67 & 41.06 & 54.30 \\
LDFusion    & 66.11 & \underline{55.15} & \textbf{74.67} & \underline{44.04} & 46.88 & \underline{57.37} \\
EMMA  & 65.91 & 52.39 & 73.87 & 42.52 & 46.46 & 56.23 \\
SAGE  & 66.18 & 51.83 & \underline{74.52} & 42.07 & 41.95 & 55.31 \\
SigFusion   & 66.52 & 53.63 & 73.07 & 42.36 & 44.22 & 55.96 \\
FAR   & \textbf{67.56} & \underline{55.15} & 73.86 & \textbf{45.57} & \textbf{48.74} & \textbf{58.17} \\
\bottomrule
\end{tabular}

\end{table}

\begin{figure}[!t]
    \centering
    \includegraphics[width=\linewidth]{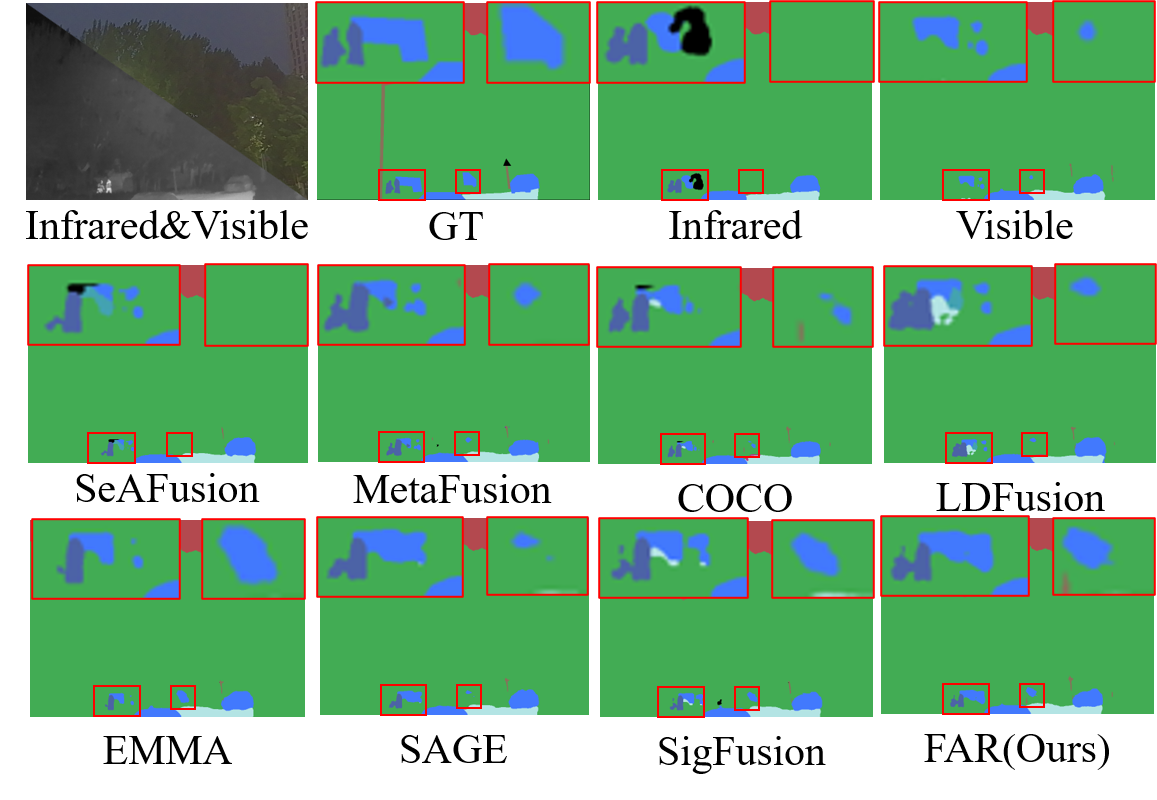} %
    \caption{Segmentation results on FMB dataset.}
    \label{fig:FMB_seg1}
\end{figure}

\begin{figure}[!t]
    \centering
    \includegraphics[width=\linewidth]{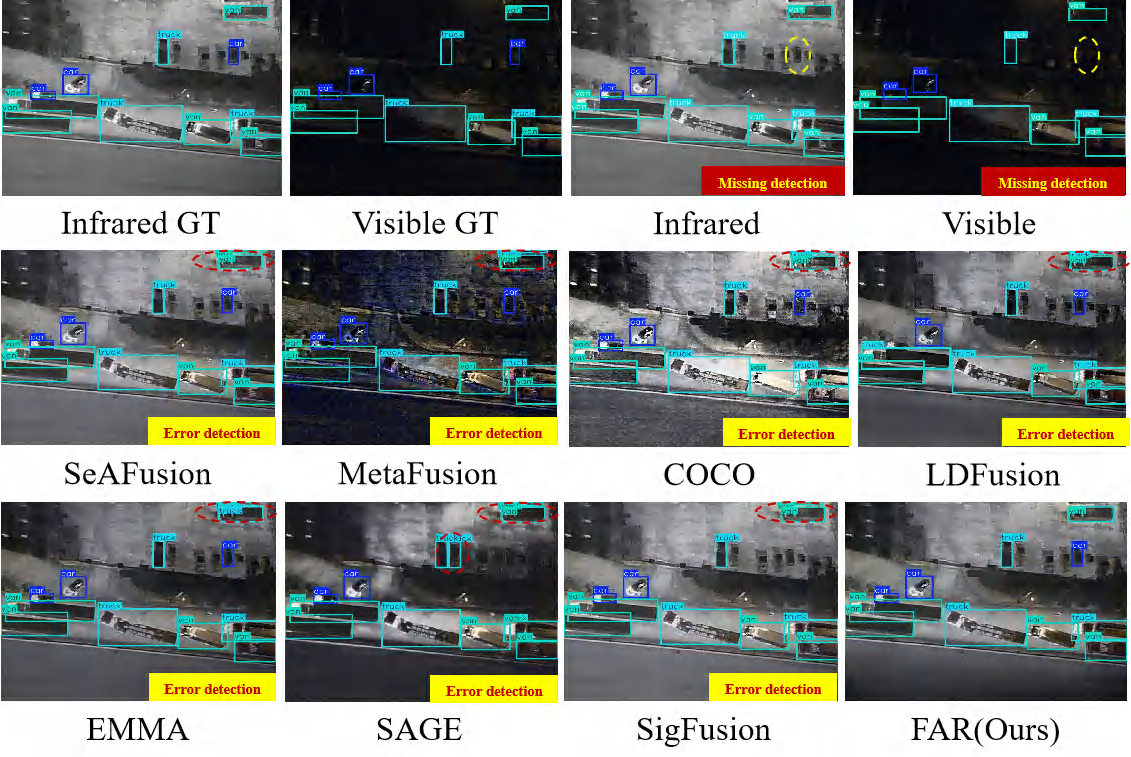} %
    \caption{Object detection results on DroneVehicle dataset.}
     
    \label{fig:drone_detect}
\end{figure}

\subsection{Downstream Vision Tasks}
While the preceding quantitative and qualitative evaluations establish the effectiveness of FAR in preserving complementary source information, fusion quality alone does not fully characterize its utility for scene understanding. We therefore further examine whether these gains translate into semantically discriminative representations on two representative high-level vision tasks: semantic segmentation and object detection.

\noindent \textbf{Segmentation Performance.}
We conduct semantic segmentation experiments on the FMB dataset using SegFormer-B5~\cite{xie2021segformer}, using a separate model for each input method and a common data split. Each SegFormer-B5 model was trained for 10,000 iterations on $640\times640$ crops with AdamW, cross-entropy loss, and a polynomial learning-rate schedule. As shown in Table~\ref{tab:fmb_seg}, our method achieves the highest mIoU of {72.466\%} and the best IoU scores in seven semantic categories. The visual comparisons in Fig.~\ref{fig:FMB_seg1} further show more complete and spatially consistent predictions, particularly for small foreground objects in low-illumination regions, with clearer boundaries and fewer fragmented or misclassified areas. These quantitative and qualitative results suggest that the proposed source-referenced fusion strategy better preserves task-relevant complementary information for semantic perception. The \textit{Bicycle} category occurs relatively infrequently in the dataset, resulting in a limited number of samples available for learning. In the test set, it appears in only one image, corresponding to 871 annotated pixels. Moreover, some fusion methods do not preserve its discriminative features sufficiently well. Consequently, the segmentation models trained on the images produced by these methods fail to recognize the \textit{Bicycle} category in the test sample, resulting in an IoU of zero.

\noindent \textbf{Detection Performance.}
We conduct object detection experiments on the DroneVehicle dataset using YOLOv8-L~\cite{jiang2022review}, fine-tuning a separate detector for each fusion method for 300 epochs with a batch size of 24. As shown in Table~\ref{tab:dv_ap5095}, FAR achieves the highest overall mAP$_{50:95}$ of 58.17\% and the best AP on three categories. The visual comparisons in Fig.~\ref{fig:drone_detect} further show that all competing methods suffer from both missed detections and false positives, whereas our method yields accurate detections, particularly for challenging targets such as Van and Freight Car. These quantitative and qualitative results suggest that FAR enhances object saliency while suppressing redundant background interference, thereby better preserving task-relevant information for accurate localization and classification in downstream detection tasks.

\subsection{Ablation Study}
We evaluate recurrent reassessment, semantic context, and feedback supervision on FMB as shown in Table~\ref{tab:ablation}. A0 is the initial draft; A1 assesses the initial draft and updates the fusion state once without recurrent reassessment; A2 removes SCE; A3 removes $\mathcal{L}_{\mathrm{feedback}}$ while retaining
the three-step structure; and A4 is the complete model.

For a fair and design-independent comparison, the ablation uses only
no-reference IQA metrics. Source preservation is already evaluated by
source-referenced metrics in the main comparison, while FAR's supervision,
SPA evidence, and feedback objective are themselves
source-informed; reusing similar criteria could favor its internal priors.
No-reference IQA instead evaluates final perceptual quality and possible
artifacts. NIQE measures natural-image statistics,BRISQUE quantifies spatial distortions, MUSIQ measures learned multi-scale perceptual quality, and TOPIQ-NR emphasizes semantics-aware top-down assessment.

\begin{table}[!t]
  \caption{Ablation study on FMB. Bold and underlining indicate the best and second-best results, respectively.}
\label{tab:ablation}
\centering
  \footnotesize
  \setlength{\tabcolsep}{2.5pt}
    \begin{tabular}{@{}lccccccc@{}}
      \toprule
      ID & Steps & SCE & $\mathcal{L}_{\mathrm{fb}}$
         & NIQE$\downarrow$ & BRISQUE$\downarrow$
         & MUSIQ$\uparrow$ & TOPIQ-NR$\uparrow$ \\
      \midrule
      A0 & 0 & No  & No  & 5.207 & 28.239 & 52.504 & 0.354 \\
      A1 & 1 & Yes & Yes & 5.287 & \textbf{26.947} & 52.407 & 0.359 \\
      A2 & 3 & No  & Yes & \underline{4.875} & 27.380
         & \underline{53.166} & \underline{0.366} \\
      A3 & 3 & Yes & No  & 5.660 & 27.678 & 52.213 & 0.352 \\
      A4 & 3 & Yes & Yes & \textbf{4.869} & \underline{27.088}
         & \textbf{53.966} & \textbf{0.376} \\
      \bottomrule
    \end{tabular}%

\end{table}

\textbf{Overall refinement (A0 vs. A4).} As shown in Table~\ref{tab:ablation},
A4 outperforms A0 across all metrics, validating that complementary pixel- and
semantic-level source-referenced self-feedback improves the initial draft.

\textbf{Recurrent refinement (A1 vs. A4).} With SCE and
$\mathcal{L}_{\mathrm{feedback}}$ fixed, A4 improves three of four metrics
over A1, supporting recurrent reassessment over a single update despite A1's
slight BRISQUE advantage.

\textbf{Semantic self-supervision (A2 vs. A4).} With three updates and
$\mathcal{L}_{\mathrm{feedback}}$ fixed, A4 outperforms A2 across all metrics,
with the TOPIQ-NR gain specifically supporting the role of annotation-free SCE
in improving semantics-aware perceptual quality.

\begin{figure}[!t]
\centering
\includegraphics[width=\linewidth]{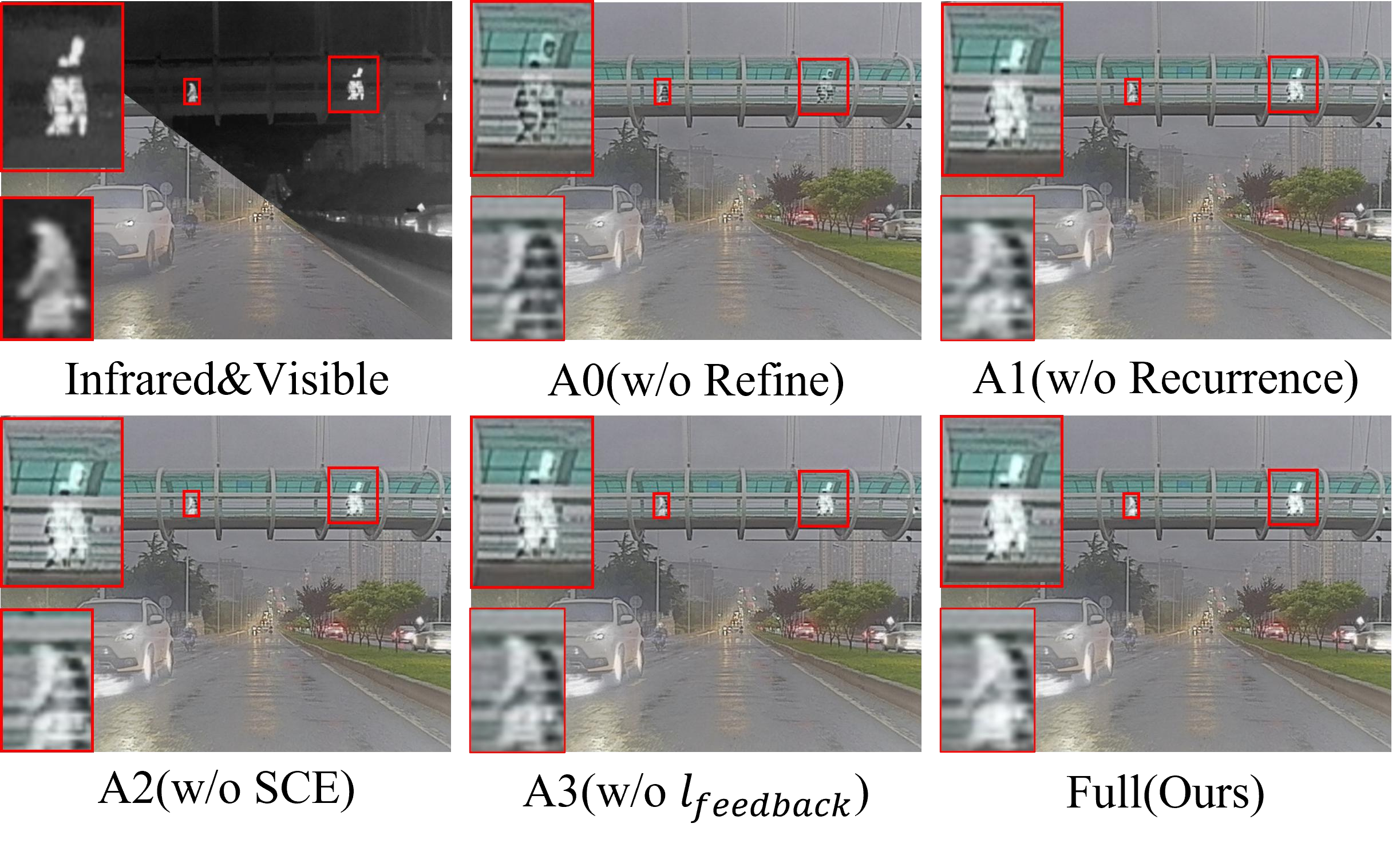}
\caption{Qualitative ablation on FMB. The highlighted regions compare thermal responses across the variants in Table~\ref{tab:ablation}.}
\label{fig:ablation_visual}
\end{figure}

\textbf{Feedback supervision (A3 vs. A4).} With three updates and SCE fixed,
A4 outperforms A3 across all metrics, confirming that deficit closure and
low-evidence preservation make recurrent updates more effective.
\begin{figure}[!t]
    \centering
    \includegraphics[width=\linewidth]{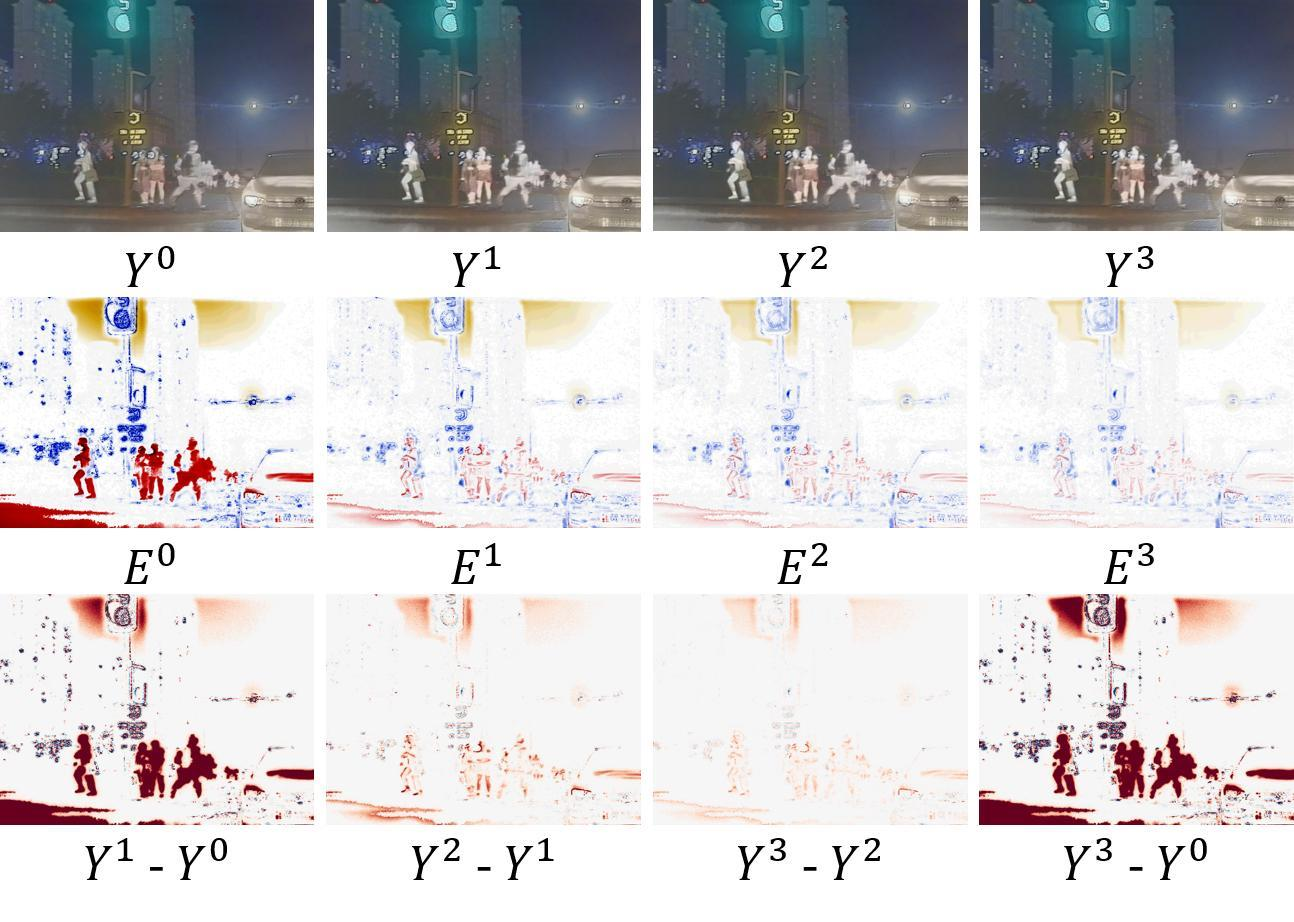} %
    \caption{Visualization of Evidence-Guided Refinement Trajectories across Iterations.}
    \label{fig:trajectory}
\end{figure}
Fig.~\ref{fig:ablation_visual} compares the ablation outputs on FMB. Without refinement, the pedestrians retain a weaker thermal response. The partial variants recover some thermal contrast, while the full model preserves a more complete response across the pedestrians.

\subsection{Hyperparameter Study}
We compare the initial draft with one, two, and three refinement steps on FMB (Table~\ref{tab:refine_step}). To examine how refinement evolves, we separately measure the relative output change $u_t$ and the mean SPA evidence $\bar E$ before each update. For step $t\geq 1$, we compute
\begin{equation}
  u_t=\frac{\|\mathbf{Y}^t-\mathbf{Y}^{t-1}\|_1}
                {\|\mathbf{Y}^{t-1}\|_1}, \qquad
  \bar E=\frac{1}{HW}\sum_p\max_{k\in\mathcal{K}} E_{k,p}^{t-1}.
\end{equation}
The maximum selects the strongest cue at each pixel $p$. The relative update decreases at each step in every recorded sequence, with means of 4.30\%, 1.07\%, and 0.53\%. Mean evidence falls from 0.0468 before the first update to 0.0065 before the third.

The mean update nearly halves from step two to step three, yet MUSIQ shows its largest gain at step three. MUSIQ falls from 52.504 to 52.139 over the first two steps, then rises to 53.966. Moving from two to three steps also lowers NIQE by 0.294 and raises TOPIQ-NR by 0.009, although BRISQUE worsens from 25.289 to 27.088.

We stop after three refinement steps because the expected gains from further refinement do not justify the additional computational cost.

\begin{table}[!t]
\caption{Effect of refinement depth on FMB.}
\label{tab:refine_step}
\centering
\footnotesize
\setlength{\tabcolsep}{2.2pt}
\renewcommand{\arraystretch}{1.05}
\begin{tabular}{@{}crrrrrr@{}}
\toprule
Step & NIQE$\downarrow$ & BRISQUE$\downarrow$ & MUSIQ$\uparrow$ & TOPIQ-NR$\uparrow$ & $u_t$ (\%) & $\bar E$ \\
\midrule
0 & 5.207 & 28.239 & 52.504 & 0.354 & --- & --- \\
1 & 5.287 & 26.947 & 52.407 & 0.359 & 4.30 & 0.0468 \\
2 & 5.163 & \textbf{25.289} & 52.139 & 0.367 & 1.07 & 0.0103 \\
3 & \textbf{4.869} & 27.088 & \textbf{53.966} & \textbf{0.376} & 0.53 & 0.0065 \\
\bottomrule
\end{tabular}
\end{table}

\subsection{Closed-Loop Refinement Trajectories}
Fig.~\ref{fig:trajectory} shows how the spatial distribution of feedback evolves. The top row follows the draft $\mathbf{Y}^0$ through $\mathbf{Y}^3$. In the middle row, red, blue, and yellow denote thermal, visible-structure, and illumination evidence, respectively. Maps $\mathbf{E}^0$--$\mathbf{E}^2$ guide the three updates. The final map $\mathbf{E}^3$ records residual evidence after the last update and does not trigger further refinement. The bottom row shows the three successive output differences and the cumulative change $\mathbf{Y}^3-\mathbf{Y}^0$.

The first update concentrates on pedestrians and foreground structures. For the third pedestrian from the left, the initial evidence covers only part of the illuminated face, yet the correction extends across the face. EFR gates multiscale features, so the decoder can propagate a correction beyond the pixels with strong evidence. Subsequent updates are weaker as the evidence around the pedestrians subsides.

\subsection{Illumination Source Selection}
SPA selects infrared as the illumination reference only when its intensity range is sufficient and its mean intensity exceeds the mean visible luminance. Otherwise, it selects the visible image. The same choice determines the low-frequency reference for SPA and the source features supplied to the illumination branch of EFR.

\begin{figure*}[!t]
\begin{minipage}[t]{0.48\textwidth}
\centering
\includegraphics[width=\linewidth]{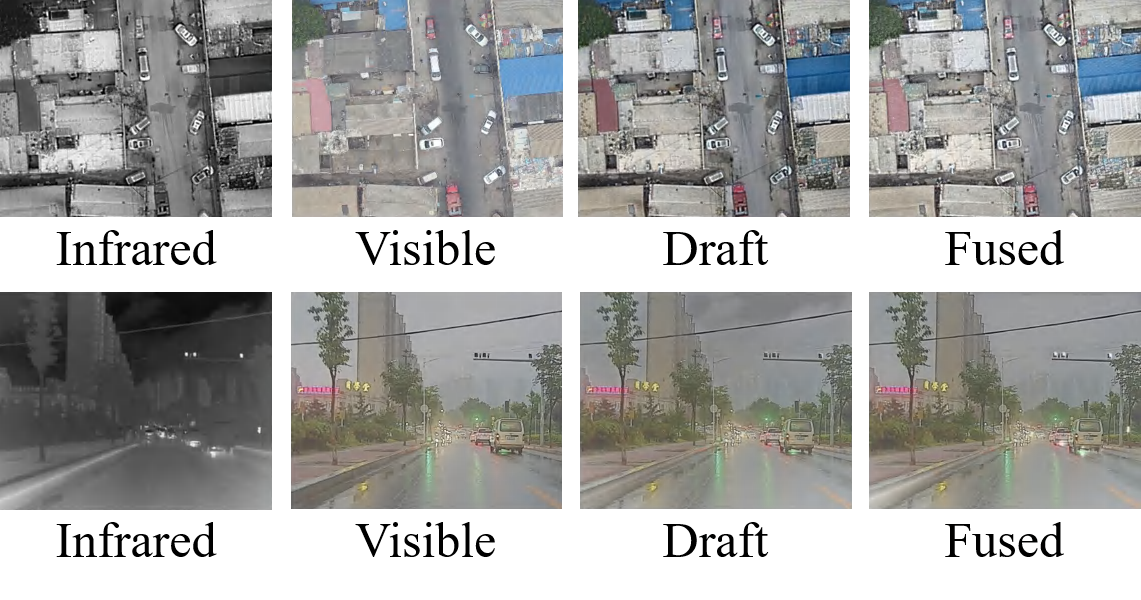}
\caption{Qualitative fusion results in the daytime scenario.}
\label{fig:daytime}

\end{minipage}\hfill
\begin{minipage}[t]{0.48\textwidth}
\centering
\includegraphics[width=\linewidth]{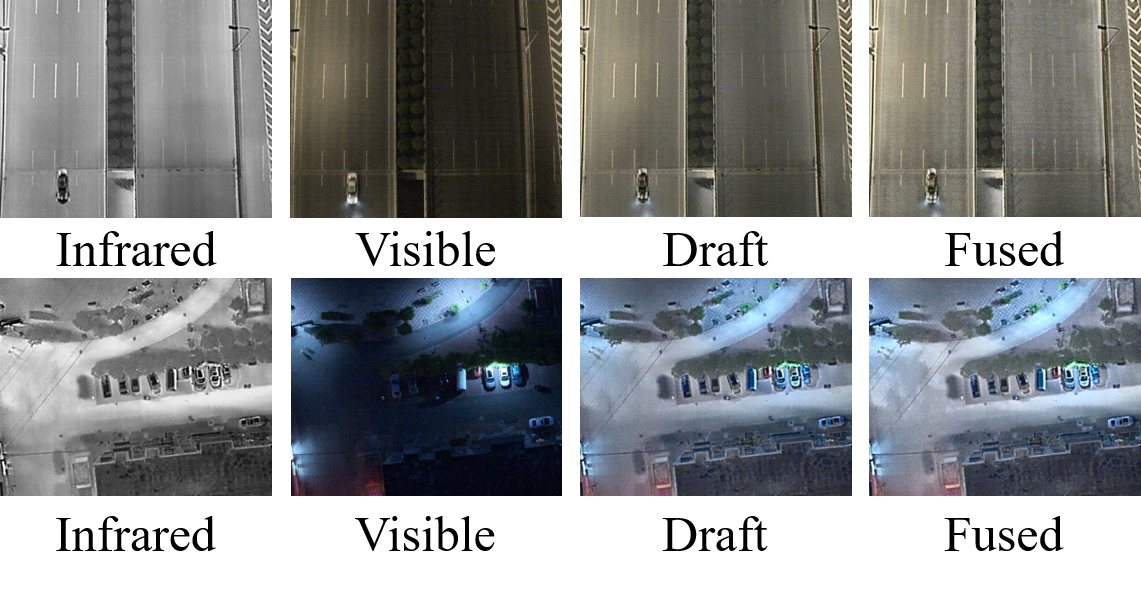}
\caption{Qualitative fusion results in the nighttime scenario.}
\label{fig:nightime}

\end{minipage}
\end{figure*}

Figs.~\ref{fig:daytime} and~\ref{fig:nightime} illustrate how this rule affects the brightness of the draft. In the daytime scenes, refinement brings the output closer to the visible luminance. In the nighttime scenes, the visible input reveals little of the road surface, and the refined output more closely follows the infrared brightness distribution.

\begin{figure*}[!t]
\centering
\includegraphics[width=0.9\linewidth]{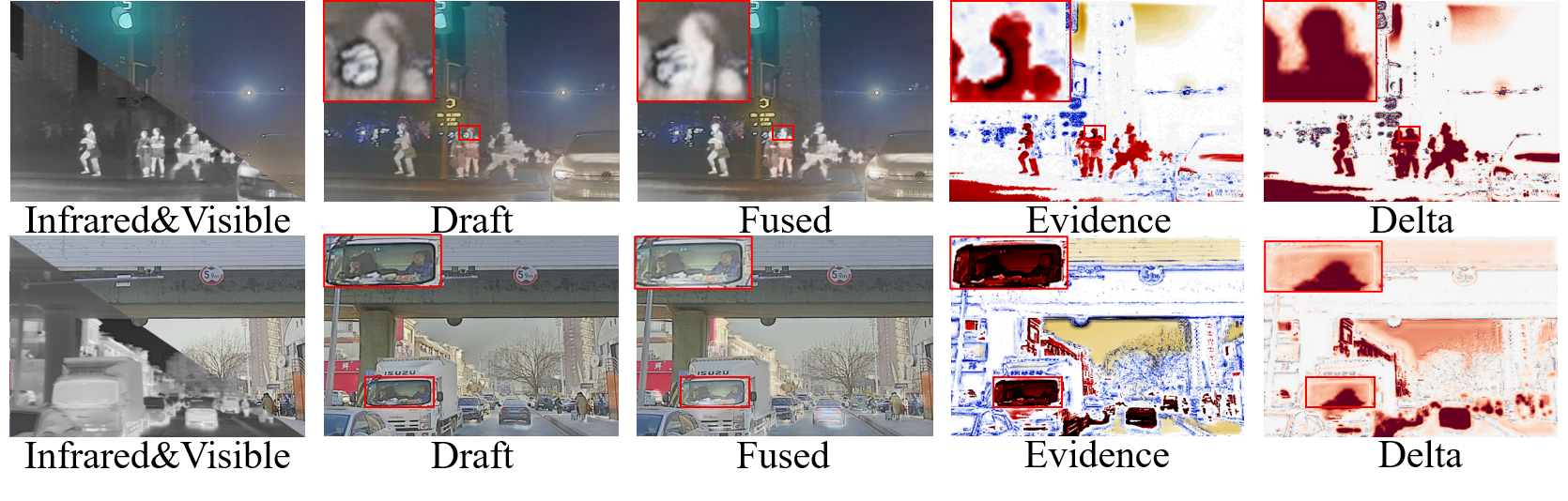}
\caption{Evidence sensitivity on FMB. The examples show the source images, initial draft, final result, first-step evidence, and cumulative refinement.}
\label{fig:sensitivity}
\end{figure*}

\begin{figure*}[!t]
\begin{minipage}[t]{0.48\textwidth}
\centering
\includegraphics[width=\linewidth]{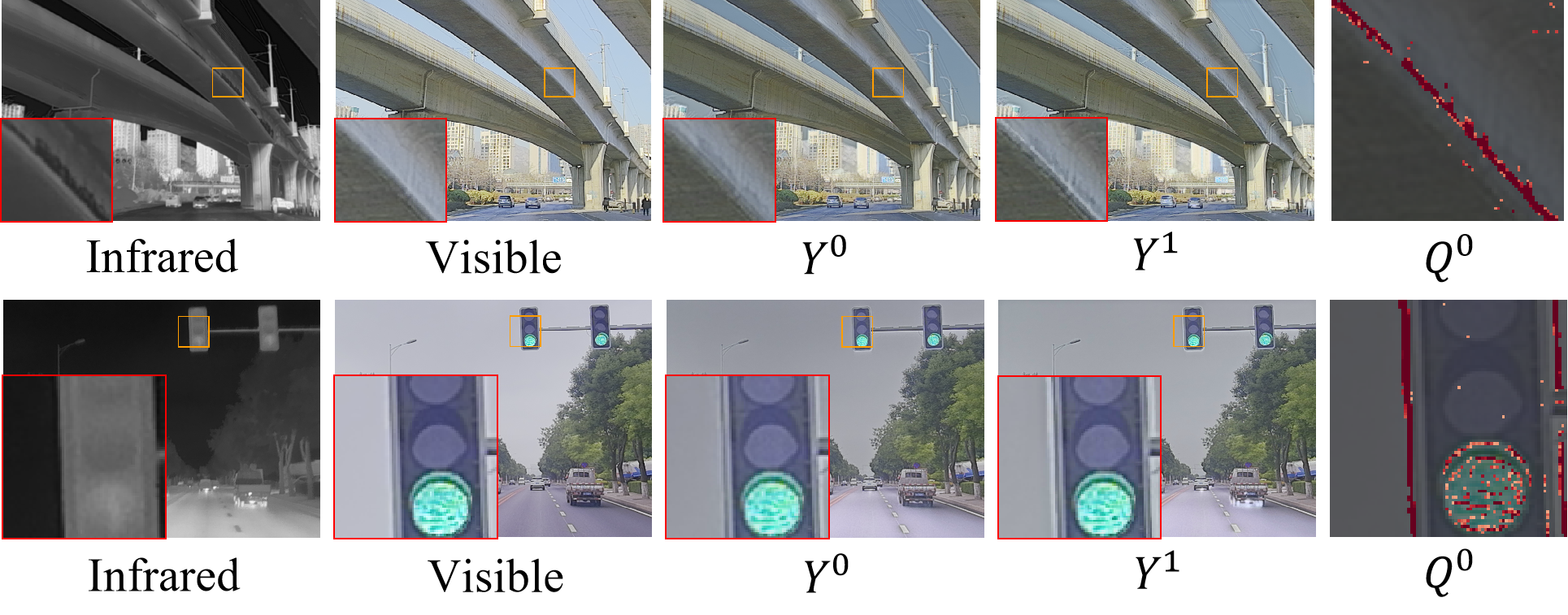}
\caption{Visible-direction guidance for a brightening correction.}
\label{fig:q1}

\end{minipage}\hfill
\begin{minipage}[t]{0.48\textwidth}
\centering
\includegraphics[width=\linewidth]{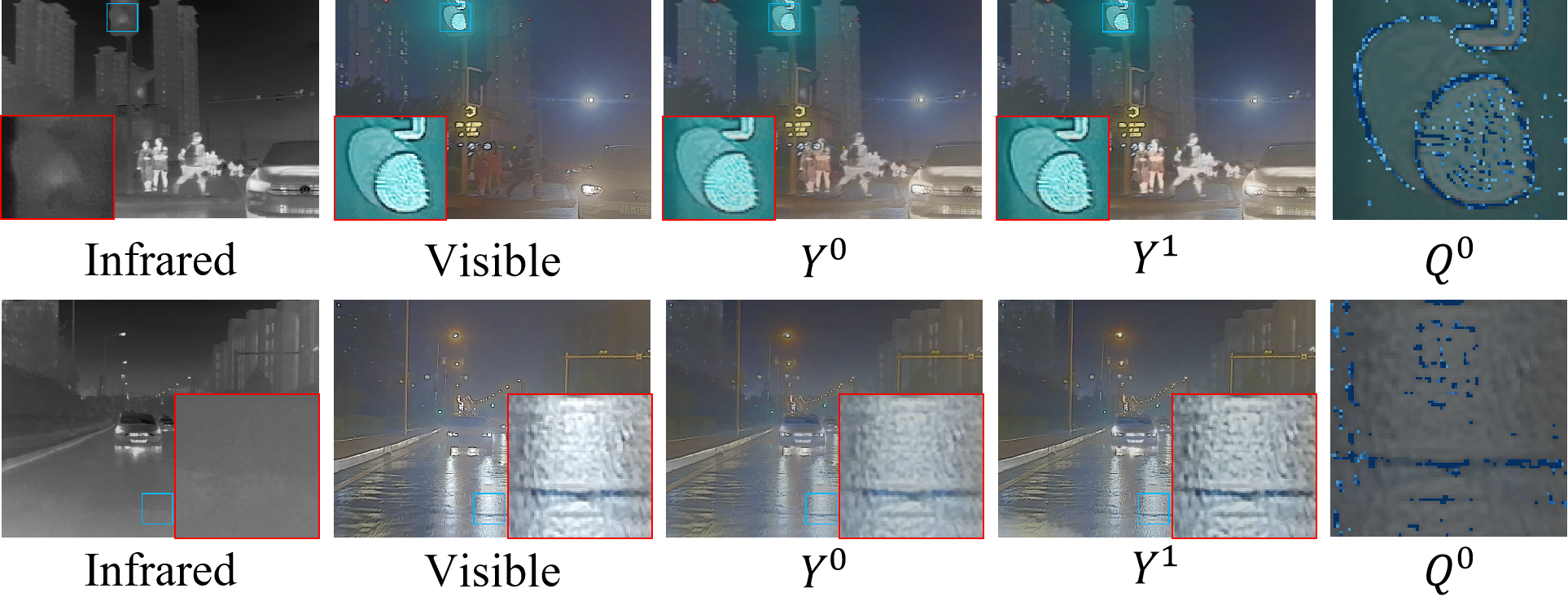}
\caption{Visible-direction guidance for a darkening correction.}
\label{fig:q2}

\end{minipage}
\end{figure*}

\subsection{Evidence Sensitivity and Visible-Direction Guidance}
Fig.~\ref{fig:sensitivity} compares the initial and final fusion results with the first-step SPA evidence and the cumulative image-domain refinement. In the first example, strong illumination obscures part of the pedestrian in the evidence map, while the refinement recovers a more complete pedestrian structure. In the second example, a strong evidence response appears near the vehicle bumper, while the update also preserves structures around the drivers. These examples illustrate how EFR combines evidence with multiscale source features and semantic context to produce spatially coherent updates.

Visible-structure evidence measures a deficit in the magnitude of local contrast. The corresponding direction restores the source polarity, allowing the update to brighten or darken different locations. Figs.~\ref{fig:q1} and~\ref{fig:q2} illustrate the first recurrent update in brightening and darkening cases, respectively. In both examples, the signed guidance improves local structure through selective changes to the draft. The displayed first-step result is an intermediate prediction, while the final fusion result is obtained after three updates.

\section{Conclusion}
We have presented Fuse--Assess--Refine (FAR), a recurrent framework for
infrared--visible image fusion that learns without fused ground truth,
task annotations, or external prompts. The central insight is that the
source pair can reveal which cues are underrepresented in a fused image
without uniquely determining how to restore them. FAR therefore
measures these deficits explicitly and learns the corresponding
corrections in feature space. At each step, SPA assesses visible structure,
thermal saliency, and illumination against reliable source responses.
SCE supplies semantic context learned through agreement-aware DINOv2
distillation. EFR combines this context with the evidence and
directions from SPA to determine where and how strongly to update
features at each scale.
Reassessing the decoded image against the same source references
allows feedback to evolve differently for each cue within a region.
For example, as the thermal response of a pedestrian is recovered,
the evidence for further thermal enhancement can diminish even if
visible contours still require refinement. Feedback supervision encourages the
model to reduce these deficits while limiting changes to regions
where the initial draft already preserves the source cues. Fusion and
downstream experiments support the value of this selective refinement
for visual quality and scene understanding.

\clearpage
\bibliographystyle{IEEEtran}
\bibliography{FAR_TNNLS_40}
\end{document}